\documentclass[sigconf]{acmart}
\AtBeginDocument{%
  }

\acmSubmissionID{307}

\copyrightyear{2027}
\acmYear{2027}
\setcopyright{cc}
\setcctype{by}
\acmConference[KDD '27]{Proceedings of the 33rd ACM SIGKDD Conference on Knowledge Discovery and Data Mining V.1}{August 01--05, 2027}{San Jose, CA, USA}
\acmBooktitle{Proceedings of the 33rd ACM SIGKDD Conference on Knowledge Discovery and Data Mining V.1 (KDD '27), August 01--05, 2027, San Jose, CA, USA}
\acmDOI{10.1145/3862868.3871580}
\acmISBN{979-8-4007-3134-1/2027/08}

\usepackage[utf8]{inputenc} % allow utf-8 input
\usepackage[T1]{fontenc}    % use 8-bit T1 fonts
\usepackage{hyperref}       % hyperlinks
\usepackage{url}            % simple URL typesetting
\usepackage{booktabs}       % professional-quality tables
\usepackage{amsfonts}       % blackboard math symbols
\usepackage{nicefrac}       % compact symbols for 1/2, etc.
\usepackage{microtype}      % microtypography
\usepackage{xcolor}         % colors
\usepackage{graphicx}
\usepackage{diagbox}
\usepackage{multirow}
\usepackage{pifont}
\newcommand{\cmark}{\ding{51}}
\newcommand{\xmark}{\ding{55}}
\newcommand{\etal}{ et al.}

\begin{document}

\title{RipScape: A Multi-scene Rip Current Dataset with Diverse Environmental Conditions and Scene-invariant Detection}

\author{Shenyang Qian}
\email{shenyang.qian@student.unsw.edu.au}
\affiliation{%
  \institution{University of New South Wales}
  \city{Sydney}
  \state{NSW}
  \country{Australia}
}

\author{Mitchell D. Harley}
\email{m.harley@unsw.edu.au}
\affiliation{%
  \institution{University of New South Wales}
  \city{Sydney}
  \state{NSW}
  \country{Australia}
}

\author{Imran Razzak}
\email{Imran.razzak@mbzuai.ac.ae}
\affiliation{%
  \institution{Mohamed bin Zayed University of Artificial Intelligence}
  \city{Abu Dhabi}
  \state{Abu Dhabi}
  \country{United Arab Emirates}
}

\author{Robert Brander}
\email{rbrander@unsw.edu.au}
\affiliation{%
  \institution{University of New South Wales}
  \city{Sydney}
  \state{NSW}
  \country{Australia}
}

\author{Jasmin C. Lawes}
\email{JLawes@slsa.asn.au}
\affiliation{%
  \institution{Surf Life Saving Australia}
  \city{Sydney}
  \state{NSW}
  \country{Australia}
}

\author{Yang Song}
\email{yang.song1@unsw.edu.au}
\affiliation{%
  \institution{University of New South Wales}
  \city{Sydney}
  \state{NSW}
  \country{Australia}
}

\renewcommand{\shortauthors}{Shenyang Qian et al.}

\begin{abstract}
Rip currents are strong and narrow offshore currents, characterized by darker water, fewer breaking waves and visually ambiguous boundaries, that pose significant hazards to swimmers, yet remain challenging to detect in real-world coastal environments. Existing deep learning approaches are limited by the lack of training data designed to capture real-world variability across both environmental conditions (e.g., waves, tides) and human-related factors (e.g., camera viewpoints). Prior datasets for rip current detection rarely account for these factors in a structured manner, limiting their ability to represent the complexity of real-world scenarios. To address this gap, we introduce RipScape, a new dataset that explicitly captures variation in environmental conditions, temporal context, and observation viewpoint. RipScape comprises 10,185 training images and 24 test videos spanning diverse coastal scenes, with rich combinations of environmental dynamics and heterogeneous viewpoints. Building on this dataset, we propose a scene-invariant rip current detector that mitigates feature variation induced by these factors and improves cross-scene generalization. Extensive experiments demonstrate that RipScape provides substantially improved diversity and realism compared to existing benchmarks, and that our method achieves stronger generalization performance across challenging real-world conditions. The RipScape dataset and code are publicly available at \url{https://huggingface.co/datasets/anonrip/RipScape} and \url{https://github.com/qwerzxc24/Scene-invariant-rip-current-detector}.
\end{abstract}

\begin{CCSXML}
<ccs2012>
   <concept>
       <concept_id>10010147.10010178.10010224.10010245.10010250</concept_id>
       <concept_desc>Computing methodologies~Object detection</concept_desc>
       <concept_significance>500</concept_significance>
       </concept>
   <concept>
       <concept_id>10010147.10010178.10010224.10010245.10010247</concept_id>
       <concept_desc>Computing methodologies~Image segmentation</concept_desc>
       <concept_significance>500</concept_significance>
       </concept>
   <concept>
       <concept_id>10010405.10010432.10010437.10010438</concept_id>
       <concept_desc>Applied computing~Environmental sciences</concept_desc>
       <concept_significance>300</concept_significance>
       </concept>
 </ccs2012>
\end{CCSXML}

\ccsdesc[500]{Computing methodologies~Object detection}
\ccsdesc[500]{Computing methodologies~Image segmentation}
\ccsdesc[300]{Applied computing~Environmental sciences}
\keywords{Datasets and evaluations, rip current detection, computer vision, deep learning}
\maketitle

\section{Introduction}
Rip currents are fast, narrow offshore flows that form in the surf zones of many beaches globally~\citep{castelle2016rip}. They pose a significant risk to coastal safety, as they can quickly pull swimmers into deeper water, leading to panic, exhaustion, or drowning. While rip currents, particularly channelized and boundary rip currents occupying surf-zone channels, may exhibit visual cues such as fewer breaking waves and darker water~\citep{castelle2016rip}, the visual appearance of their boundaries is often indistinct and varies with changing water levels and breaking-wave patterns, making them difficult for the average beachgoer to identify~\citep{slsa_summer_drowning_2024_25}. Consequently, rip current detection relies on experienced lifeguards, creating significant resourcing challenges, particularly across large and unpatrolled coastal stretches. These challenges highlight the urgent need for efficient automated rip current detection for public safety, with camera-based automated monitoring systems offering a promising solution for real-time deployment.

\begin{figure*}[htbp]
  \centering
  \includegraphics[width=0.98\textwidth]{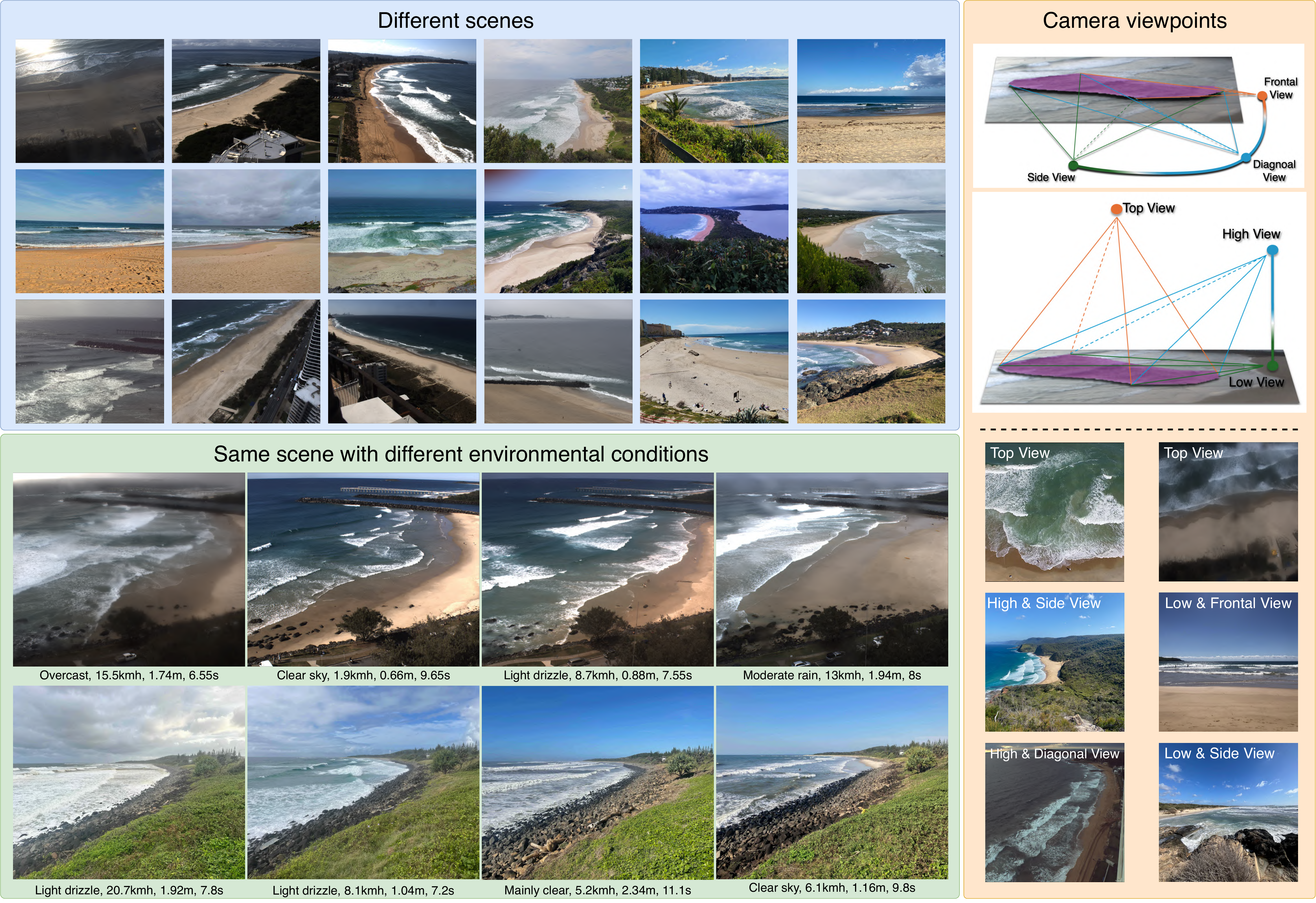}
  \caption{ \textbf{Same scene with different environmental conditions} shows two scenes under different weather conditions, wind speeds (km/h), wave heights (m) and wave periods (s). \textbf{Camera viewpoints:} Definitions of the viewpoint categories along the horizontal and vertical dimensions.}
  \Description{Rip-current images under different scene and environmental conditions, along with definitions of different vertical and horizontal viewpoints.}
  \label{fig:viewpoint}
\end{figure*}

Conventional non-learning-based rip current detection methods typically rely on time-averaged imagery or optical flow to identify regions of decreased wave breaking or offshore-directed surface flow~\citep{holman2007argus, anderson2021quantifying, derian2017wavelet, mcgill2022rip,philip2016detecting}. While effective in controlled settings, these methods require manual parameter tuning and depend on several minutes of stationary video. Recent advances in deep learning have driven major progress in computer vision tasks such as object detection and semantic segmentation, motivating their application to rip current detection ~\citep{choi2024xai,desilva2021automated,dumitriu2023rip,rampal2022rip,rashid2021ripdet}. However, their effectiveness is constrained by the limited scenes and representativeness of available datasets. Building such datasets is inherently challenging: data collection and annotation require expert knowledge, and rip currents exhibit high spatiotemporal variability, with ambiguous boundaries and appearances that depend strongly on environmental conditions and observation viewpoints (Figure~\ref{fig:viewpoint}). These challenges hinder the development of models that generalize reliably to real-world coastal environments.

To address this gap, we introduce RipScape, a new rip current dataset comprising 10,185 training images and 24 test videos (16,212 frames), collected from coastal imaging stations, aerial imagery, and citizen-contributed observations across 301 nearshore scenes in Australia. This focus on Australia is motivated by its extensive beaches and the significant coastal safety risks posed by rip currents. The dataset is designed to capture variability in beach environments, camera viewpoints, and temporal conditions, with broad coverage of environmental factors such as weather, wave conditions, and coastal morphology. Importantly, RipScape emphasizes viewpoints most relevant to coastal safety, particularly low-angle, beachgoer perspectives where rip currents are typically observed in practice. Unlike existing datasets dominated by high-altitude or drone imagery, these perspectives often provide partial or ambiguous views of rip currents, with increased interference from surrounding wave patterns. To systematically capture this challenge, we introduce a discrete quantization scheme for camera viewpoints (Figure~\ref{fig:viewpoint}) and curate data across diverse perspective categories. Each instance is annotated using horizontal and oriented bounding boxes as well as polygon masks, and labeled with rip current subtypes (channelized, boundary, and flash), enabling a wide range of downstream tasks.

Currently, the largest rip current dataset, RipVIS~\cite{dumitriu2025ripvis}, includes 150 annotated videos with 163,528 frames. Although it contains more images, it lacks sufficient diversity in environmental conditions and camera angles (Table~\ref{tab:comp_with_ripvis} and Figure~\ref{fig:compareRipVis}). It provides 74 distinct scenes and does not include long-term image collection within the same scene, resulting in much more limited diversity in environmental conditions. Moreover, most of these videos were captured either by drones or from elevated viewpoints overlooking the beach, restricting the range of observation perspectives. Video-based rip current datasets also tend to suffer from data redundancy, since channelized rip currents usually do not change substantially over short time intervals, making adjacent frames highly similar. More detailed discussions are provided in Section 2.

In addition, the diversity of images leads to substantial intra-class feature variations that make detection challenging. Existing deep learning-based methods~\citep{rashid2021ripdet,zhu2022yolo, dumitriu2023rip, rashid2021ripdet}, however, ignore this issue and still formulate rip current detection as a standard object detection task. Therefore, we develop a rip current detection method based on Mamba-YOLO~\citep{wang2025mambayolo} as a baseline for this dataset. Specifically, we introduce an adversarial autoencoder to learn scene-invariant rip current representations in a latent space, together with Maximum Mean Discrepancy (MMD) and contrastive losses to reduce cross-scene feature discrepancies. We further design a viewpoint-prior module to guide backbone feature extraction, and an auxiliary viewpoint prediction head to enhance viewpoint awareness, rather than relying solely on texture and pattern cues.

Our main contributions are summarized as follows:
\begin{itemize}
\item \textbf{RipScape dataset:} We introduce a diverse rip current dataset with 26,397 images and video frames across 301 nearshore scenes in Australia, annotated with multiple labeling formats and metadata on environmental conditions and viewpoints, enabling realistic evaluation under real-world variability.
\item \textbf{Benchmarking and analysis:} We establish comprehensive benchmarks with state-of-the-art detectors, demonstrating improved generalization and highlighting the challenges of real-world rip current detection.
\item \textbf{Scene-invariant detection:} We propose a rip current detector that learns scene-invariant representations to mitigate feature variation across environments and viewpoints.
\end{itemize}

\section{Related Work}
\textbf{Deep learning-based rip current detection.} Recently, rip current detection has been formulated using deep learning as either an object detection~\citep{desilva2021automated, rashid2021ripdet,rashid2023reducing, zhu2022yolo} or instance segmentation~\citep{dumitriu2023rip,dumitriu2025ripvis} task. These methods mainly build upon state-of-the-art detectors pretrained on the MSCOCO dataset, with fine-tuning and simple architectural modifications, such as the use of joint dilated convolutions. Other studies have explored alternative paradigms, for instance, De Silva\etal~\citep{desilva2023ripviz} combined anomaly detection with optical flow analysis, modeling non-rip-current flow patterns as normal behavior during training and treating anomalies as rip current regions. Rampal\etal~\citep{rampal2022rip} and Choi\etal~\citep{choi2024xai} applied interpretable deep learning techniques on the trained rip current classification models to localize rip currents by computing feature importance maps. Nevertheless, the research on rip current detection is still constrained by the limited scale and diversity of available datasets.

\textbf{Rip current datasets.} The earliest rip current dataset developed for training deep learning models was released by De Silva\etal~\citep{desilva2021automated}, containing 1,740 images with rip currents and 700 without. Most images were cropped from aerial imagery and annotated using horizontal bounding boxes. Zhu\etal~\citep{zhu2022yolo} further supplemented it with 1,352 high-resolution drone images. Dumitriu\etal~\citep{dumitriu2023rip} pointed out that horizontal bounding boxes are inadequate for capturing the irregular shape of rip currents. Therefore, they added polygon annotations and reformulated rip current detection as an instance segmentation task. In their subsequent work~\citep{dumitriu2025ripvis}, they introduced a new large-scale rip current instance segmentation dataset, RipVIS, which contains 150 videos (163,528 frames) with rip currents and 34 videos (48,800 frames) without. These videos are mainly captured from aerial or high-altitude drone perspectives. Another dataset was released by Choi\etal~\citep{choi2024xai}, consisting of 110,215 images of Haeundae Beach collected from cameras installed at four different viewpoints. In addition, Qian\etal~\citep{qian2025ripgan} proposed using GANs to generate synthetic rip current images for data augmentation. However, their work still focused primarily on aerial-view image generation and lacked effective methods for other viewpoints.

\begin{figure}[htbp]
  \centering
  \includegraphics[width=1\linewidth]{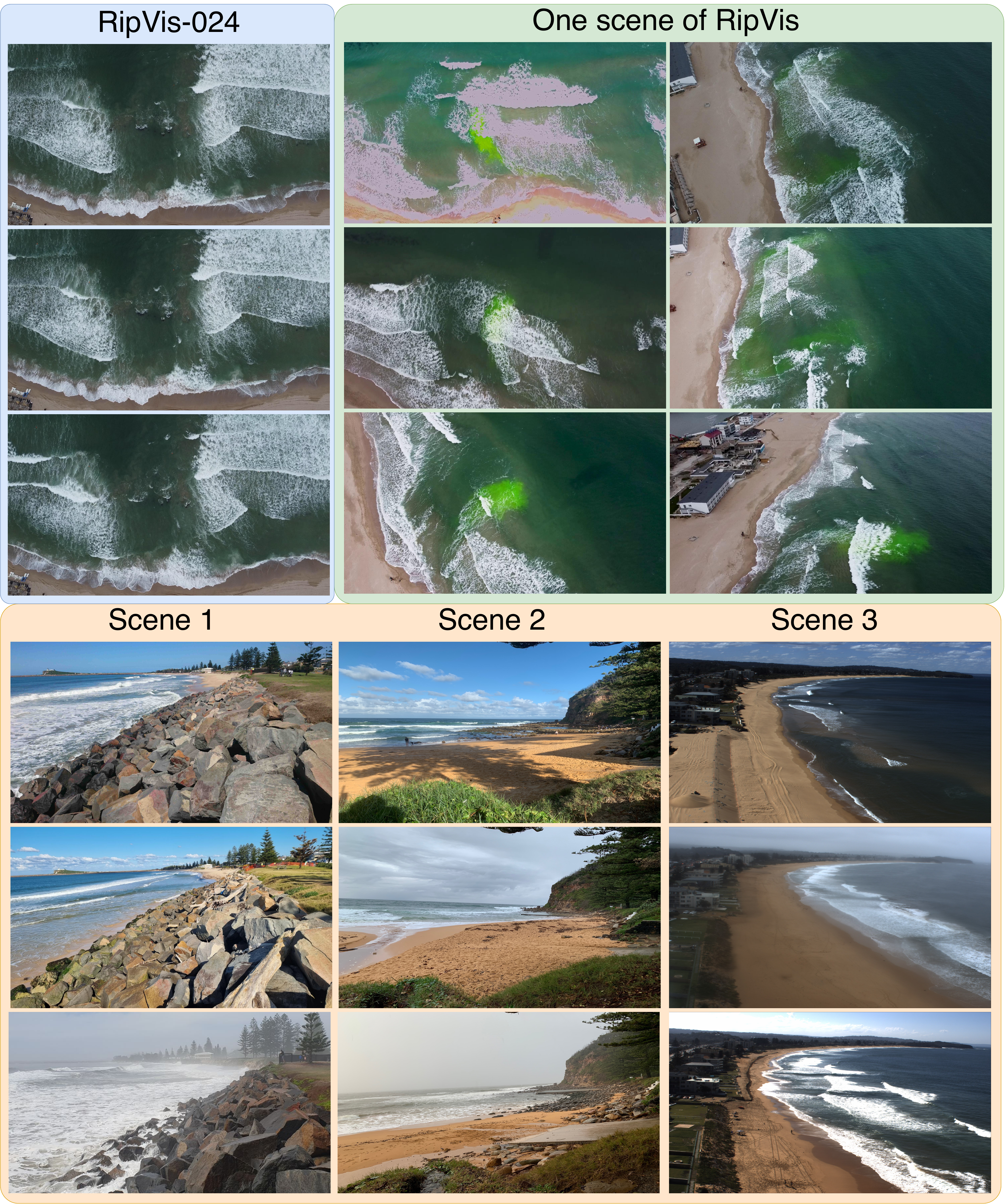}
  \caption{\textbf{RipVIS-024} shows three randomly selected video frames to illustrate the redundancy. The columns under \textbf{One scene of RipVIS} present six different videos captured from the same scene in RipVIS. In contrast, the three columns on the right display images collected from three scenes in our dataset under different environmental conditions, highlighting the greater diversity of our dataset.}
  \Description{Top left: three rip-current frames from RipVIS-024. Top right: samples from different videos captured in the same scene in RipVIS. Bottom: sample images from three scenes in RipScape.}
  \label{fig:compareRipVis}
\end{figure}

Although these studies have made contributions to rip current research, they have a common limitation: insufficient diversity in environmental conditions. Taking RipVIS~\citep{dumitriu2025ripvis}, currently the largest rip current dataset, as an example, although it contains 150 rip current videos (163,528 frames), our analysis shows that it covers 74 distinct scenes, most of which are captured from drones. In addition, most of these scenes contain only one or two videos. As shown in Figure~\ref{fig:compareRipVis}, although a few scenes include multiple videos, the environmental conditions, such as weather and wave conditions, remain similar, making it difficult to ensure sufficient data diversity. In contrast, our dataset emphasizes diversity across scenes, viewpoints, and repeated collection under different times and conditions, thereby better reflecting real-world complexity. Moreover, due to the nature of video-based collection, RipVIS may also suffer from data redundancy. Specifically, rip currents, especially channelized rips, often remain relatively stable over short time intervals, making adjacent frames within a video highly similar (Figure~\ref{fig:compareRipVis}). If the video sampling frequency is reduced, fewer images will be collected, but the amount of useful information retained may not differ substantially. As a result, a larger number of frames does not necessarily translate into greater scene diversity. Furthermore, 13 test videos share overlapping scenes with part of the training data, which may introduce data leakage and make the benchmark results less reliable.

\begin{table*}[htbp]
\centering
\caption{Comparison with RipVIS.}
\label{tab:comp_with_ripvis}
\resizebox{0.85\textwidth}{!}{
\begin{tabular}{l p{1.5cm} p{2.7cm} c p{3cm} p{2.7cm} p{2.7cm}}
\toprule
Dataset & Source & Quantity & Scene & Long-term Collection & Annotation Format & Meta data \\
\midrule
RipVIS & Videos & 163,528 images with rip currents (150 videos) & 74 & Unknown & Polygon & Unknown \\
\hline
Ours & Images and videos & 10,185 training images \& 16,212 test images (24 videos) & 301 &  Mainly from 2023 to 2025 & Horizontal and oriented bounding box, polygon & Location, time, environmental conditions, viewpoint \\
\bottomrule
\end{tabular}}
\end{table*}

\section{RipScape Dataset}

\subsection{Data Collection and Annotation}
The training set in our dataset was sourced from Argus coastal imaging stations~\cite{holman2007argus}, CoastSnap citizen science stations~\cite{harley2022coastsnap}, Nearmap~\cite{nearmap2025}, and fieldwork collected by the team. Argus is a coastal monitoring system installed on elevated buildings that captures beach images at regular 30-minute intervals, primarily providing images from high viewpoints. It has been deployed across 14 beaches in Australia, with multiple cameras placed at different locations and horizontal viewpoints around each beach, covering a total of 47 distinct scenes. CoastSnap is a citizen science project in which the public captures beach images using fixed mounts installed around the coast, providing data from a wider range of vertical and horizontal viewpoints and covering 61 different scenes. Top-down-view images are primarily cropped from aerial imagery captured at different times along the Australian coastline, provided by Nearmap, covering 156 different scenes.

To enrich the dataset with more beachgoers' viewpoint imagery, we conducted fieldwork on beaches and collected 471 images and 52 videos using mobile phones from the beachgoers' perspective, covering 37 distinct scenes. For the same rip current, videos were also captured from different horizontal viewpoints to ensure diversity while avoiding excessive repetition. To reduce redundancy in these videos, video frames were extracted at a low sampling rate of 0.5 FPS, resulting in 1,049 images. Overall, the training data covers a wide range of scenes and viewpoints. Furthermore, long-term data collection was conducted at most sites. Specifically, for images obtained from Argus, CoastSnap, and Nearmap, all available historical records were collected, with the majority of images acquired between 2023 and 2025. For the beaches covered by our fieldwork, we conducted repeated visits to collect data. This enables the dataset to better capture the complexity and variability of real-world scenarios.

To evaluate the detector performance in unseen scenarios, we collected another 24 videos (16,212 frames, extracted at 0.5 FPS) from various perspectives on 16 Australian beaches, using smartphones (15 videos) and drones (9 videos). These test videos were collected from different beaches than the training images, ensuring no overlap between the training and testing phases.

The dataset was annotated by a multidisciplinary team of eight annotators, comprising rip-current researchers, computer vision researchers, and professional lifeguards with relevant experience in rip-current identification, coastal monitoring, image annotation, and beach safety. Images were randomly divided into multiple packages and independently assigned to different annotators for initial labelling. Each annotated image was subsequently cross-reviewed by at least one additional member of the annotation team, ensuring that all annotations were verified by a team member other than the original annotator. Disputed cases, including uncertainty regarding the presence of a rip current, annotation boundaries, subtype assignments, and observation viewpoints, were discussed collectively by the annotation team. During these discussions, team members examined the relevant visual evidence, compared the case with similar annotated examples, and considered the practical experience of rip-current researchers and professional lifeguards before reaching a consensus on the final label. 

Our annotation protocol was guided by two practical principles: (1) ambiguous rip-current-like patterns were annotated as rip currents unless there was clear visual or contextual evidence indicating otherwise; and (2) rip currents that were excessively small or distant were excluded because they are less relevant to practical beach-safety applications and cannot be annotated reliably. We further assigned a subtype label to each rip-current instance to support rip-current-related research beyond detection. Besides, previous work~\citep{dumitriu2023rip} has suggested that polygon annotations better represent the irregular shapes of rip currents; however, the influence of annotation format on detection performance remains unclear. We therefore provide horizontal bounding boxes, oriented bounding boxes, and polygons, enabling systematic investigation of the most appropriate annotation format for rip-current detection. To describe observation viewpoints, we also developed an image-level discrete quantization scheme with two dimensions: horizontal and vertical. Each dimension contains three categories representing how rip currents are observed from different perspectives (Figure~\ref{fig:viewpoint}). This scheme provides a simple and consistent representation of viewpoint information and facilitates the analysis of dataset diversity and model performance across different observation conditions.

\begin{table*}[htbp]
\centering
\scriptsize
\caption{Statistics by data source and viewpoint of training data.}
\label{tab:viewpoint_dist}
\renewcommand{\arraystretch}{1.2}
\resizebox{0.85\textwidth}{!}{
\begin{tabular}{c|cccc||l|ccc|c}
\toprule
\multicolumn{5}{c||}{Data Source} & \multicolumn{5}{c}{Viewpoint} \\
\midrule
 & Argus & CoastSnap & Fieldwork & Nearmap
 &  & Side view & Diagonal view & Frontal view & Total \\
\hline
\multirow{2}{*}{Quantity}
 & 4725 & 1296  & 1520 & 2644 
 & High view & 1119 & 3990 & 294 & 5403 (53.0\%) \\
  & (46.3\%) & (12.7\%) & (14.9\%) & (26.0\%)
 & Low view & 334 & 1179 & 359 & 1872 (18.4\%) \\
\cline{1-5}
\multirow{2}{*}{Scenes}
 & 47 & 61 & 37 & 156
 & Top view & / & / & / & 2910 (28.6\%) \\
\cline{6-10}
 & (15.6\%) & (20.3\%) & (12.3\%) & (51.8\%)
 & Total & 1453 (20.0\%) & 5169 (71.1\%) & 653 (9.0\%)
 &  \\
\bottomrule
\end{tabular}}
\end{table*}

\subsection{Data Statistics}
\begin{figure*}[htbp]
  \centering
  \includegraphics[width=1\textwidth]{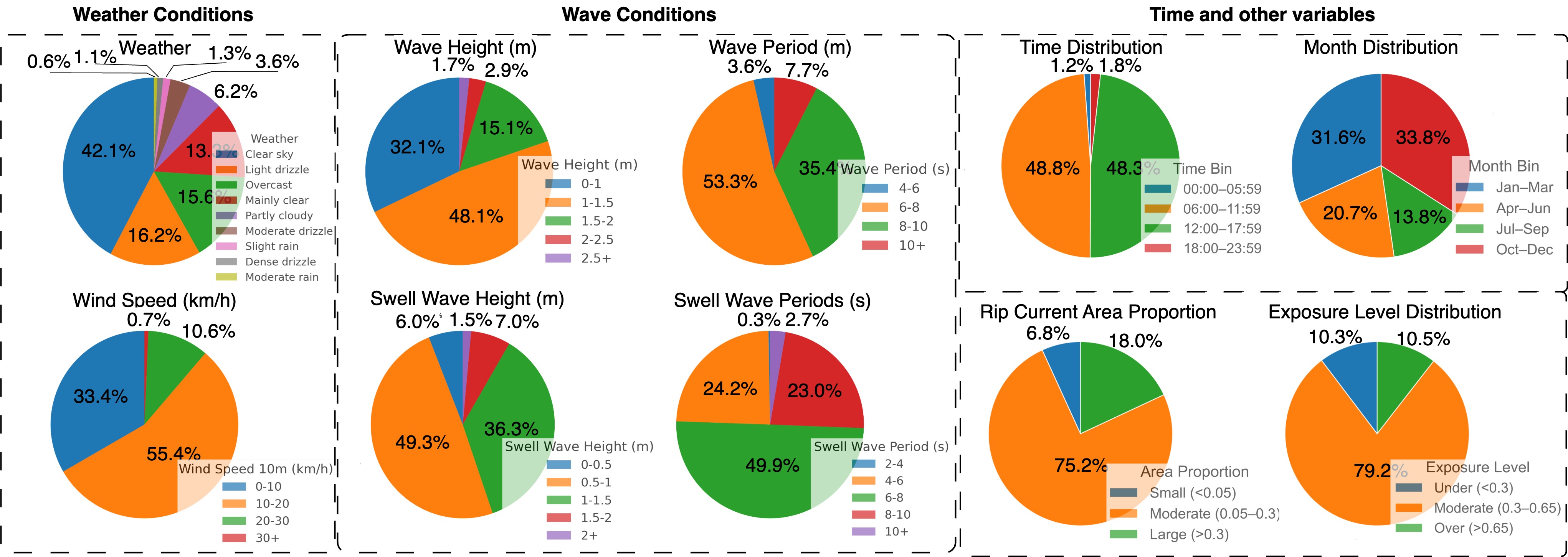}
  \caption{ Distribution of dataset samples across weather conditions, wind speed, wave conditions, collection time, object size, and exposure level.}
  \Description{Pie-chart distributions of the RipScape dataset across weather conditions, wind speeds, wave conditions, collection times, object sizes, and exposure levels.}
  \label{fig:pie_statis}
\end{figure*}

Figure~\ref{fig:pie_statis} and Table~\ref{tab:viewpoint_dist} present statistics of the training set to highlight its diversity. The training set includes 21,014 annotated rip currents, averaging 2.06 instances per image, and covers 301 nearshore scenes along the Australian coastline. We define a scene as rip currents observed at a specific location from a specific viewpoint. Temporally, the dataset spans all daylight hours from 5 a.m. to 7 p.m. and covers the period from 2003 to 2025, with most samples collected between 2023 and 2025. Appendix A provides additional information on the scenes and sampling times included in the dataset. The long-term collection period and broad scene coverage enable the dataset to capture diverse environmental conditions. As shown in Figure~\ref{fig:pie_statis}, these include weather, wind speed, wave height and period, as well as swell height and period.

The dataset includes three rip-current subtypes: channelized, boundary, and flash rip currents. Their distribution is inherently imbalanced, reflecting the natural occurrence patterns and observability of different rip-current types in real-world coastal environments rather than an artificially balanced sampling strategy. Channelized rip currents account for 93\% of the dataset because they are generally more persistent and more frequently observed. Boundary rip currents constitute approximately 6\%, whereas flash rip currents account for only 1\%. The limited representation of flash rip currents is consistent with their transient and short-lived nature, which makes them substantially more difficult to observe and capture in images.

As shown in Table~\ref{tab:viewpoint_dist}, the dataset covers diverse camera viewpoints, ranging from aerial and elevated views to beachgoer perspectives. High and diagonal views account for a larger proportion of the dataset because they typically cover a wider field of view. In practice, diagonal-view images often include long stretches of coastline with multiple rip currents, whose appearances may vary from side-like to frontal-like depending on distance. Therefore, the actual viewpoint distribution is likely more balanced than the annotations indicate.

We additionally report exposure levels because shadows and surface reflections can substantially affect rip-current visibility. Following the NightCity dataset~\cite{tan2021night}, we quantify exposure diversity and show that the dataset retains a majority of well-exposed samples while preserving sufficient challenging cases for robust detection under varying lighting conditions. The dataset also covers a wide range of object scales: 75\% of rip currents are of moderate size (0.05--0.3 of image area), while 6.8\% are very small and 18\% are large, which helps improve robustness across targets of different sizes.

The test set consists of 24 videos (16,212 frames) collected from 16 beaches and 18 distinct scenes, with no overlap with the training set. It contains 28,285 rip current annotations, with an average of 2.8 rip currents per frame. In terms of vertical viewpoint, the test videos consist of 6 low view, 17 high view, and 1 top view video. Regarding horizontal viewing, they include 7 side view, 15 diagonal view, and 1 frontal view video. The test set is designed to assess model generalization in unseen scenes, and therefore is less diverse than our training data. Table \ref{tab: test-vid} presents the detailed information on them, including camera angles, frame count, rip current types and annotation quantity.

\begin{table}[htbp]
\centering
\caption{Information on test videos. (\textit{Quantity} denotes the number of rip currents per frame.)}
\resizebox{1\linewidth}{!}{
\begin{tabular}{ccccp{2cm}cc}
\toprule
Video Index & Horizontal View & Vertical View & Frame Count & Rip Types & Quantity & Frame Index \\
\midrule
0  & Diagonally & Low & 475 & channlized & 1.1 & 000000-000474 \\ 
1  & Side & High & 658 & channlized and boundary & 2.5 & 000475-001132 \\ 
2  & Diagonally & Low & 830 & channlized & 1.0 & 001133-001962 \\ 
3 & Diagonally & Low & 507 & channlized & 1.0 & 001963-002469\\ 
4 & Side & Low & 214 & channlized & 1.0 & 002470-002683\\ 
5 & Side & High & 463 & channlized & 2.0 & 002684-003146\\ 
6 & Diagonally & High & 450 & channlized & 1.0 & 003147-003596\\ 
7 & -- & Top & 201 & channlized & 1.0 & 003597-003797\\ 
8 & Frontal & High & 2005 & channlized & 1.6 & 003798-005802 \\ 
9 & Diagonally & High & 255 & channlized & 1.0 & 005803-006057 \\ 
10 & Diagonally & High & 279 & channlized & 3.4 & 006058-006336 \\ 
11 & Side & High & 704 & channlized and boundary & 2.2 & 006337-007040\\ 
12 & Side & High & 1819 & channlized & 3.2 & 007041-008859\\ 
13 & Diagonally & High & 892 & channlized & 2.0 & 008860-009751\\ 
14 & Side & High & 644 & channlized and boundary & 2.0 &009752-010395\\ 
15 & Diagonally & High & 1070 & channlized & 1.0 & 010396-011465 \\ 
16 & Diagonally & High & 913 & channlized & 2.0 & 011466-012378\\ 
17 & Diagonally & High & 505 & channlized & 1.4 & 012379-012883\\ 
18 & Diagonally & Low & 454 & channlized & 1.1 & 012884-013337\\ 
19 & Diagonally & High & 401 & channlized & 1.6 & 013338-013738\\ 
20 & Diagonally & Low & 502 & channlized & 1.0 & 013739-014240\\ 
21 & Diagonally & High & 461 & channlized & 1.0 & 014241-014701\\ 
22 & Side & High & 753 & channlized & 1.0 & 014702-015454\\ 
23 & Diagonally & High & 757 & channlized & 1.9 & 015455-016211 \\ \bottomrule
\end{tabular}}
\label{tab: test-vid}
\end{table}

\begin{figure*}[htbp]
  \centering
  \includegraphics[width=1\textwidth]{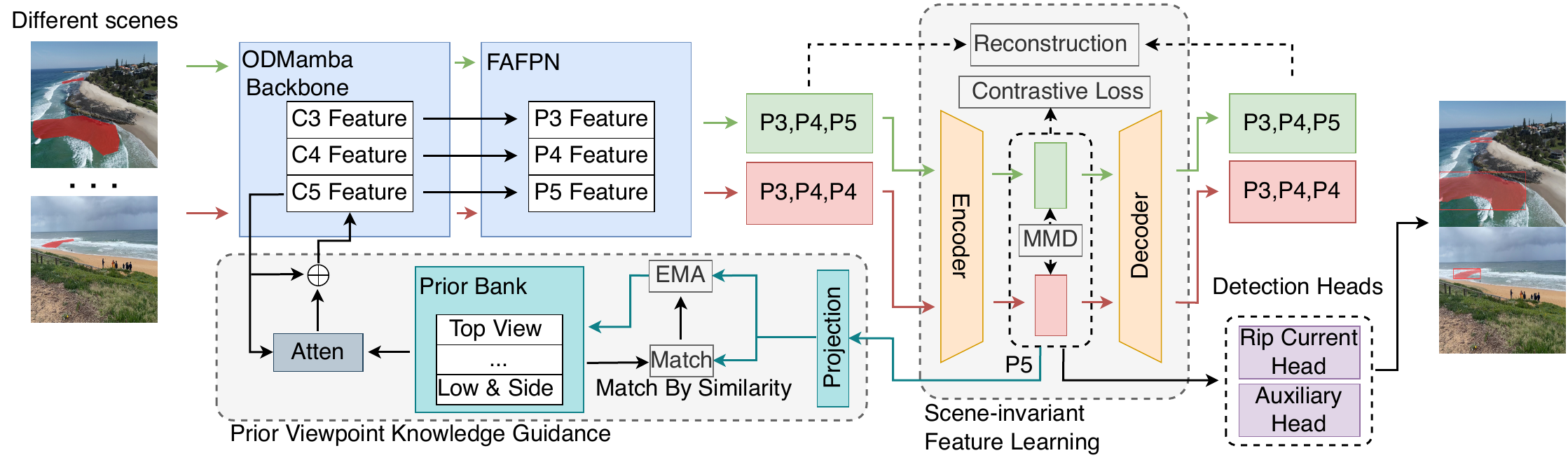}
  \caption{The framework of our scene-invariant rip current detector.}
  \Description{Framework of the proposed scene-invariant rip-current detector. Viewpoint-specific priors are used to guide multi-scale feature learning, while reconstruction, contrastive learning, and MMD alignment are applied to reduce scene-dependent variation. The resulting features are passed to the detection heads and an auxiliary viewpoint prediction head.}
  \label{fig:framework}
\end{figure*}

\section{Scene-invariant Rip Current Detector}
The appearance of rip currents is highly sensitive to environmental and observational factors, leading to considerable intra-class feature variation. Consequently, existing detectors often exhibit degraded performance in unseen environments. To address this issue, we develop a Mamba-YOLO-based baseline incorporating a scene-invariant feature learning block, a viewpoint-prior knowledge guidance block, and an auxiliary viewpoint prediction head.

\textbf{Mamba-YOLO.} Mamba-YOLO~\citep{wang2025mambayolo} is a recent real-time object detector that integrates the YOLO framework with selective state space models (SSMs), aiming to improve long-range dependency modeling while maintaining the efficiency required for practical detection tasks. Since Mamba-YOLO achieved the best overall performance on our dataset, we built our method on top of it.

\textbf{Scene-invariant feature learning block.} Our design is inspired by MMFA-AAE~\citep{lin2020multidomain}, which learns domain-generalized representations through adversarial autoencoding. We treat images from different scenes as separate domains. Specifically, the neck feature $X$ is mapped into a latent representation $H=E(X)$ and reconstructed by a decoder $D(\cdot)$. A reconstruction loss ensures that $H$ retains information required for rip current detection. We further apply Maximum Mean Discrepancy (MMD) regularization to align latent feature distributions across scenes, encouraging scene-invariant yet discriminative representations. Unlike MMFA-AAE, we omit the domain discriminator because adversarial training was unstable in our experiments. Instead, a supervised contrastive loss~\citep{khosla2020supervised} is used to bring rip current representations closer in the latent space. We do not define negative samples in the contrastive learning, as wave textures may closely resemble rip currents, and treating them as background negatives could distort the learned rip current representation.

\textbf{Prior viewpoint knowledge guidance.} Since viewpoint is one of the main external factors affecting rip current appearance, we introduce a prior viewpoint guidance block to explicitly inject viewpoint knowledge into feature learning. These priors are constructed from the highest layer \(P5\) of hidden features according to viewpoint labels, which contains stronger semantic information. Each \(P5\) feature is resized to a fixed spatial size and then grouped by its viewpoint category. For each viewpoint category, we maintain \(k\) prior features in a memory bank (i.e., Prior Bank in Figure~\ref{fig:framework}). During training, the current feature is matched with the most similar prior in the corresponding category, and the selected prior is updated by Exponential Moving Average (EMA). The stored priors are then fused with the backbone \(C5\) feature through an attention block in subsequent iterations. In this way, historical viewpoint knowledge guides feature extraction during training and can also enhance relevant features in unseen scenes at test time.

\textbf{Auxiliary viewpoint prediction head.} We put an auxiliary prediction head for viewpoint categories, which provides explicit supervision on viewpoint categories, encouraging the model to encode richer viewpoint-related cues. This not only improves adaptation to viewpoint variation but also reduces the tendency of the detector to rely excessively on wave textures for prediction.

\begin{table*}[htbp]
  \centering
   \scriptsize
    \caption{Rip current detectors' performance on the test set. \textbf{bb}, \textbf{obb} and \textbf{seg} represent horizontal bounding box, oriented bounding box and polygon-based detection tasks. \underline{Underline} indicates the best performance for each annotation format. \textbf{Bold} indicates the best performance among all models. \textcolor{blue}{Blue} indicates results obtained using only publicly available training data.}
  \resizebox{0.85\textwidth}{!}{
\begin{tabular}{l|ccc|ccc|ccc|ccc}
\toprule
\multirow{2}{*}{Method}
& \multicolumn{3}{c|}{Precision}
& \multicolumn{3}{c|}{Recall}
& \multicolumn{3}{c|}{$AP_{50}$}
& \multicolumn{3}{c}{$F_2$} \\
\cmidrule{2-4}
\cmidrule{5-7}
\cmidrule{8-10}
\cmidrule{11-13}
& bb & obb & seg
& bb & obb & seg
& bb & obb & seg
& bb & obb & seg \\
    \midrule
    RCNN series  & 0.253 & 0.201 & 0.422 & 0.541 & 0.507& 0.469  & 0.373 & 0.349 & 0.429 & 0.441 & 0.389 & 0.459 \\
    YOLOv8m & 0.604 & 0.615 & 0.755 & 0.358 & 0.403 & 0.466 & 0.460 & 0.469 & 0.601 &  0.390 & 0.433 & 0.505 \\
    YOLOv11m & \underline{0.697} & \underline{0.642} & 0.711/\textcolor{blue}{0.637} & 0.413 & \underline{0.467} & 0.463/\textcolor{blue}{0.408} & 0.552 & \underline{0.521} & 0.570/\textcolor{blue}{0.515} & 0.450 & \underline{0.494} & 0.498/\textcolor{blue}{0.440} \\
    Transformers & 0.466 & 0.578 & 0.600 & 0.296 & 0.403 & \underline{0.522} & 0.252 & 0.434 & 0.465 & 0.319 & 0.429 & 0.536 \\
    Mamba-YOLO & 0.643 & - &0.704/\textcolor{blue}{0.654} & \textbf{0.556} & - &0.504/\textcolor{blue}{0.425} & \underline{0.594}& -& 0.614/\textcolor{blue}{0.525} & \textbf{0.571} & - & 0.534/\textcolor{blue}{0.457} \\
    YOLOv10m & 0.587 & -&- & 0.384 & -&- & 0.444 & -&- & 0.413 & -&- \\
    RTMDet-m-obb & -&0.438&- & -&0.435&- & -&0.383&- & -&0.436&- \\
    Proposed & -&-&\textbf{0.805}/\textcolor{blue}{0.713} & -&-&0.518/\textcolor{blue}{0.420} & -&-&\textbf{0.666}/\textcolor{blue}{0.547} & -&-&\underline{0.558}/\textcolor{blue}{0.458}\\
    \bottomrule
  \end{tabular}}
  \label{tab:convention-test}
\end{table*}

\section{Benchmark}
\subsection{Experiment Settings}

In the rip current detection experiments, the 10,185 training images are randomly split into training and validation sets at an $85\%:15\%$ ratio, while the 16,212 testing video frames are used as the test set. In addition to our proposed baseline model, we evaluate several representative detectors across different annotation formats. These include the YOLO family (i.e., YOLOv8~\citep{yolov8_ultralytics}, YOLOv10~\citep{wang2024YOLOv10}, YOLOv11~\citep{YOLO11_ultralytics}), which is widely used in rip current research, as well as strong general-purpose detectors on MS COCO, such as Faster R-CNN~\citep{ren2016faster} and its variants (i.e., Mask Scoring R-CNN (MS R-CNN)~\citep{huang2019mask} and Oriented R-CNN~\citep{xie2021oriented}) and Rotated-RTMDet~\citep{lyu2022rtmdet}. We also include recent transformer models, including RT-DETR~\citep{zhao2024detrs}, OrientedFormer~\citep{zhao2024orientedformer} and Mask2Former~\citep{cheng2022masked}. Mamba-YOLO~\citep{wang2025mambayolo} is also included in our experiments for performance comparison with our method. Faster R-CNN variants and OrientedFormer use ResNet-101 as the backbone, while Mask2Former uses Swin-Transformer-S. In addition, YOLOv8 and YOLOv11 can be directly adapted to all three annotation formats by modifying the prediction head, and Oriented R-CNN and MS R-CNN can be regarded as extensions of Faster R-CNN for oriented bounding boxes and polygons, respectively. Therefore, the YOLO and Faster R-CNN series also provide a direct comparison for the effect of different annotation formats on detection performance. The models used in our experiments are taken directly from the Ultralytics~\citep{yolov8_ultralytics}, MMDetection~\citep{mmdetection}, and MMRotate~\citep{zhou2022mmrotate} libraries, without any architectural modifications or changes to the training settings. To ensure a fair comparison, all models are trained for a sufficient number of epochs to reach their best performance. Due to third-party licensing restrictions, 2,644 aerial-view images in RipScape are currently excluded from the public release. To provide fully reproducible benchmark results, we evaluate three representative high-performing models, YOLOv11, Mamba-YOLO, and the proposed method, using only the publicly available subset of RipScape. The same test set is used for both training configurations to ensure a fair comparison (shown in Tables~\ref{tab:convention-test} and~\ref{tab:differen view}). These experiments are conducted on a single NVIDIA RTX 4090 GPU (24 GB VRAM). Appendix B provides additional details of model implementation.

We evaluate all methods using four common object detection metrics: precision, recall, $AP\textsubscript{50}$, and $mAP\textsubscript{50:95}$. Precision and recall are computed at an IoU threshold of 0.5 and a confidence threshold of 0.3. Because beach safety applications prioritize hazard discovery, missing a rip current is more costly than producing a small number of false positives. Therefore, we report the recall-oriented $F_2$ score ($F_2 = \frac{5PR}{4P+R}$) and use $AP\textsubscript{50}$ and $F_2$ as the main comparison metrics, while treating $mAP\textsubscript{50:95}$ as supplementary because real-world deployment typically uses an IoU threshold of 0.5.

\subsection{Results}

\begin{figure*}[htbp]
  \centering
  \includegraphics[width=1\textwidth]{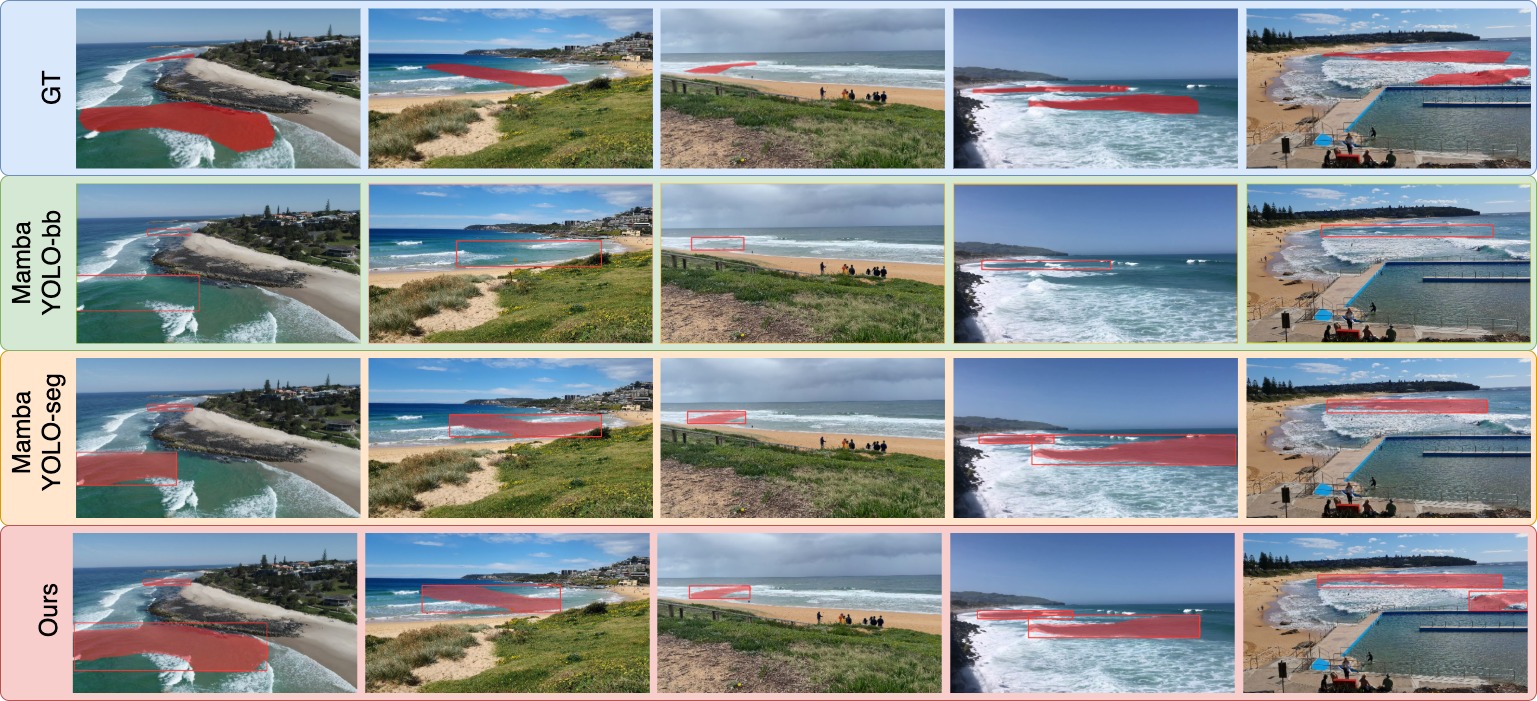}
  \caption{Samples of prediction results from the three best-performing models in the experiments.}
  \Description{Five test-image examples showing the ground-truth annotations and detection results produced by Mamba-YOLO and the proposed method.}
  \label{fig:compare_other_mamba}
\end{figure*}

\textbf{Overall Detection Performance. }
In Table~\ref{tab:convention-test}, we compare detection methods across three annotation formats, with polygon-based methods evaluated using their predicted bounding boxes for a fair comparison. For horizontal bounding box detection, Mamba-YOLO-bb achieves the best overall performance. Although YOLOv11m-bb achieves 5.4\% higher precision, its substantially lower recall results in a lower $F_2$ score, making it less suitable for public safety applications. For oriented bounding box detection, YOLOv11m-obb outperforms the other methods. For polygon-based detection, the proposed method achieves the best performance across all metrics except recall, where it is slightly outperformed by Mask2Former. Overall, polygon-based methods perform better than the other two types, suggesting that finer-grained annotations provide richer spatial information for rip current detection. Compared with Mamba-YOLO-seg, the proposed method achieves approximately 10\% higher precision with a 1.4\% increase in recall and a 2.4\% increase in $F_2$, demonstrating its ability to improve detection precision while maintaining high recall. Similar trends are observed when training on only publicly available data. Although Mamba-YOLO-seg achieves slightly higher recall, the proposed method still outperforms it in precision, $AP_{50}$, and $F_2$, demonstrating its effectiveness under reduced training data diversity. Figure~\ref{fig:compare_other_mamba} presents qualitative comparisons.
\begin{table*}[htbp]
  \centering
  \scriptsize
  \caption{Performance across different viewpoints. \textcolor{blue}{Blue} indicates results obtained using only publicly available training data.}
  \resizebox{0.85\linewidth}{!}{
  \begin{tabular}{l|cccc|cccc}
    \toprule
    \multirow{2}{*}{Viewpoint}
    & \multicolumn{4}{c|}{Ours}
    & \multicolumn{4}{c}{Mamba-YOLO} \\
    \cmidrule{2-5}
    \cmidrule{6-9}
    & Precision & Recall & $AP_{50}$ & $F_2$
    & Precision & Recall & $AP_{50}$ & $F_2$ \\
    \midrule
    Frontal View
    & 0.844/\textcolor{blue}{0.852}
    & 0.641/\textcolor{blue}{0.593}
    & 0.729/\textcolor{blue}{0.753}
    & 0.673/\textcolor{blue}{0.631}
    & 0.778/\textcolor{blue}{0.773}
    & 0.613/\textcolor{blue}{0.602}
    & 0.680/\textcolor{blue}{0.682}
    & 0.640/\textcolor{blue}{0.630} \\
    Diagonal View
    & 0.817/\textcolor{blue}{0.748}
    & 0.526/\textcolor{blue}{0.404}
    & 0.695/\textcolor{blue}{0.521}
    & 0.566/\textcolor{blue}{0.445}
    & 0.695/\textcolor{blue}{0.655}
    & 0.501/\textcolor{blue}{0.415}
    & 0.627/\textcolor{blue}{0.497}
    & 0.531/\textcolor{blue}{0.448} \\
    Side View
    & 0.780/\textcolor{blue}{0.636}
    & 0.477/\textcolor{blue}{0.381}
    & 0.621/\textcolor{blue}{0.509}
    & 0.517/\textcolor{blue}{0.414}
    & 0.725/\textcolor{blue}{0.593}
    & 0.470/\textcolor{blue}{0.421}
    & 0.599/\textcolor{blue}{0.516}
    & 0.506/\textcolor{blue}{0.447} \\
    \midrule
    Low View
    & 0.856/\textcolor{blue}{0.789}
    & 0.747/\textcolor{blue}{0.689}
    & 0.829/\textcolor{blue}{0.731}
    & 0.767/\textcolor{blue}{0.707}
    & 0.821/\textcolor{blue}{0.775}
    & 0.721/\textcolor{blue}{0.601}
    & 0.792/\textcolor{blue}{0.699}
    & 0.739/\textcolor{blue}{0.629} \\
    High View
    & 0.796/\textcolor{blue}{0.694}
    & 0.486/\textcolor{blue}{0.382}
    & 0.646/\textcolor{blue}{0.525}
    & 0.527/\textcolor{blue}{0.420}
    & 0.707/\textcolor{blue}{0.638}
    & 0.481/\textcolor{blue}{0.393}
    & 0.593/\textcolor{blue}{0.502}
    & 0.514/\textcolor{blue}{0.426} \\
    Top View
    & 0.807/\textcolor{blue}{0.940}
    & 0.894/\textcolor{blue}{0.980}
    & 0.890/\textcolor{blue}{0.980}
    & 0.875/\textcolor{blue}{0.972}
    & 0.813/\textcolor{blue}{0.909}
    & 0.905/\textcolor{blue}{0.970}
    & 0.898/\textcolor{blue}{0.937}
    & 0.885/\textcolor{blue}{0.957} \\
    \bottomrule
  \end{tabular}}
  \label{tab:differen view}
\end{table*}

\begin{table}[t]
\centering
\normalsize
\caption{Ablation study of key components of the proposed method.}
\label{tab:ab_study}
\resizebox{0.85\linewidth}{!}{
\begin{tabular}{cc|cccc}
\toprule
Scene-invariant & Viewpoint Priors & Precision & Recall &  $AP\textsubscript{50}$ & $F_2$ \\
\midrule
\xmark & \xmark & 0.704 & 0.504 & 0.614 & 0.534 \\
\cmark & \xmark & 0.793 & 0.499 & 0.647 & 0.539 \\
\xmark & \cmark & 0.752 & 0.513 & 0.657 & 0.547 \\
\cmark & \cmark & \textbf{0.805} & \textbf{0.518} & \textbf{0.666} & \textbf{0.558}\\
\bottomrule
\end{tabular}}
\end{table}

\begin{table*}[t]
\centering
\caption{Cross-Dataset Evaluation Results. * denotes the re-partitioned RipVIS dataset.}
\label{tab:diferent_train_set}
\scriptsize
\renewcommand{\arraystretch}{1.2}
\setlength{\tabcolsep}{6pt}
\resizebox{0.85\textwidth}{!}{
\begin{tabular}{c|c|c|cccc}
\toprule
Model & Training Set & Test Set & Precision & Recall &  $AP\textsubscript{50}$ & $F_2$ \\
\midrule
YOLOv8m & RipVIS* / RipVIS & RipVIS* / Ours &  0.352 / 0.213 &  0.098 / 0.211 & 0.052 / 0.113   &  0.115 / 0.211 \\
YOLOv8m & Ours & RipVIS* / Ours & 0.380 / 0.755 & 0.461 / 0.466 & 0.322 / 0.601 & 0.442 / 0.505 \\
YOLOv11m & RipVIS* / RipVIS & RipVIS* / Ours & 0.311 / 0.283 & 0.091 / 0.139 & 0.049 / 0.079 &  0.106 / 0.155  \\
YOLOv11m & Ours & RipVIS* / Ours & 0.429 / 0.711 & 0.286 / 0.463 & 0.325 / 0.570 & 0.306 / 0.498 \\
Mamba-YOLO & Ours & RipVIS* / Ours & 0.451 / 0.704 & 0.484 / 0.504 & 0.371 / 0.614 & 0.477 / 0.534 \\
Proposed & Ours & RipVIS* / Ours & \textbf{0.491} / \textbf{0.805} & \textbf{0.558} / \textbf{0.518} & \textbf{0.457} / \textbf{0.666} & \textbf{0.543} / \textbf{0.558} \\
\bottomrule
\end{tabular}}
\end{table*}

\begin{table*}[htbp]
\centering
\caption{Performance with Different Training Data Configurations}
\label{tab:wo_nearmap}
\scriptsize
\renewcommand{\arraystretch}{1.2}
\setlength{\tabcolsep}{6pt}
\resizebox{0.85\textwidth}{!}{
\begin{tabular}{c|c|c|cccc}
\toprule
Model & Training Set & Test Set & Precision & Recall &  $AP\textsubscript{50}$ & $F_2$ \\
\midrule
YOLOv11m & RipVIS* / RipVIS & RipVIS* / Ours & 0.311 / 0.283 & 0.091 / 0.139 & 0.049 / 0.079 &  0.106 / 0.155  \\
YOLOv11m & Ours & RipVIS* / Ours & 0.429 / 0.711 & 0.286 / 0.463 & 0.325 / 0.570 & 0.306 / 0.498 \\
YOLOv11m & W/O NearMap & RipVIS* / Ours & 0.369 / 0.637 & 0.456 / 0.408 & 0.275 / 0.515 & 0.435 / 0.440 \\
\hline
Mamba-YOLO & W/O NearMap & RipVIS* / Ours &  0.426 / 0.654  & 0.438 / 0.425  &  0.291 / 0.525  &  0.436 / 0.457 \\
\hline
Proposed & W/O NearMap & RipVIS* / Ours & 0.432 / 0.713 & 0.455 / 0.420 & 0.376 / 0.547 &  0.450 / 0.458  \\
Proposed & Replace NearMap & RipVIS* / Ours & \textbf{0.499} / 0.768 & 0.473 / 0.451 & 0.449 / 0.596 &  0.478 / 0.492 \\
Proposed & Ours & RipVIS* / Ours & 0.491 / \textbf{0.805} & \textbf{0.558} / \textbf{0.518} & \textbf{0.457} / \textbf{0.666} & \textbf{0.543} / \textbf{0.558} \\
\bottomrule
\end{tabular}}
\end{table*}

\textbf{Viewpoint-level Evaluation. }
To further examine model robustness under different viewing conditions, we compare the two best-performing polygon-based models, Mamba-YOLO and the proposed method, across different viewpoints in Table~\ref{tab:differen view}. For vertical viewpoints, both models achieve the highest performance on top-view images, where the overall structure of rip currents is more clearly visible, although this subset is relatively small. High-view images result in substantially lower recall, while performance across horizontal viewpoints gradually decreases from frontal to side views. These observations can be attributed to the wider coastal areas typically captured from high and side views, where complex wave patterns may interfere with rip current detection. When trained on the full dataset, the proposed method consistently outperforms Mamba-YOLO across all viewpoints except the top view. When trained using only publicly available data, the proposed method achieves higher precision across all six viewpoints and higher $AP_{50}$ across five viewpoints, although its recall is slightly lower in four viewpoints. These results indicate that the proposed method maintains its advantages in detection precision and overall detection performance across diverse viewing conditions, even with reduced training data diversity.

\textbf{Ablation Study. }
We conduct an ablation study by removing key components of the proposed method, namely the scene-invariant feature learning and the prior viewpoint knowledge guidance blocks, to evaluate their effectiveness in Table~\ref{tab:ab_study}. The results show that both components contribute positively to the detection performance, and the best results are achieved when they are incorporated together. Specifically, MMFA-AAE mainly improves detection precision, while the view priors contribute more to recall and overall balanced performance. These findings indicate that the two components are complementary, and their combination leads to the most effective rip current detection results.

\textbf{Cross-dataset Evaluation. }
To further investigate the diversity differences between RipVIS and our dataset, we conducted two cross-dataset evaluation experiments. Specifically, we evaluated the model trained on our dataset using the RipVIS test set, and evaluated the model trained on the RipVIS dataset using our test set. Since RipVIS does not provide labels for its official test set or an automatic benchmarking protocol, we repartitioned its original training and validation data (120 videos). Specifically, we selected 15 videos as the test set, ensuring that there was no scene overlap with the training data. The remaining 105 videos were then randomly split into training and validation sets at an 80\%:20\% ratio. As shown in Table~\ref{tab:diferent_train_set}, models trained on our dataset exhibit remarkable cross-domain robustness. Specifically, training YOLOv8m and YOLOv11m on our dataset yields a significant increase in $F_2$ and $AP_{50}$ on the RipVIS* test set compared to training directly on RipVIS. This dramatic gap indicates that RipScape has the visual and spatial diversity required for out-of-distribution generalization. Moreover, our proposed scene-invariant method outperforms other object detectors, further demonstrating its effectiveness in improving cross-scene generalization.

\textbf{Public Training Configurations. }
The public release of RipScape currently excludes 2,644 aerial-view images from NearMap due to third-party licensing restrictions. To assess the impact of removing these images and investigate a potential replacement strategy, we compare three training configurations: the complete RipScape training set, the publicly available subset without NearMap, and a replacement setting using 3,585 top-view images from the re-partitioned RipVIS dataset. We evaluate YOLOv11m and the proposed method under these configurations using the same test sets. As shown in Table~\ref{tab:wo_nearmap}, even without the NearMap subset, RipScape provides stronger transferable training coverage than RipVIS. The proposed method also consistently outperforms YOLOv11m, demonstrating the effectiveness of its scene-invariant design under reduced training diversity. Replacing the restricted images with public top-view samples improves the proposed method's $AP_{50}$ from 0.376 to 0.449 on RipVIS* and from 0.547 to 0.596 on our test set. Although the replacement does not fully recover the original performance, it provides a practical and fully reproducible training configuration. The remaining performance gap further highlights the complementary visual coverage provided by the original NearMap subset.

\section{Conclusion}

This paper presents a new rip current dataset containing 10,185 images collected under diverse environmental conditions, together with 24 additional videos reserved for testing. The data span 301 scenes captured between 2003 and 2025, covering substantial variations in weather, time of day, wave conditions, landscape, and camera viewpoint. By explicitly incorporating these factors, the dataset provides a more comprehensive benchmark for evaluating rip current detection methods in complex real-world scenarios. To further address the challenges posed by feature variations across different scenes, this paper also proposes a scene-invariant rip current detector as a strong baseline for the dataset. Extensive experiments and ablation studies demonstrate the effectiveness of the proposed method and validate the contribution of its key components. Overall, we believe this dataset is not only a valuable benchmark, but will also provide an impetus for future research on rip current dataset construction and the development of novel detection methodologies.

\section{Limitations and Future Work}

The present work has three main limitations. First, collecting diverse rip-current imagery is costly and time-consuming, which currently limits the overall scale of the dataset. Second, the subtype distribution is imbalanced, with channelized rips accounting for the majority of instances. Although this reflects the distribution observed in real-world data, it limits the suitability of RipScape for tasks specifically targeting boundary and flash rip currents. Third, 2,644 aerial images from Nearmap cannot currently be publicly released because of licensing restrictions, although their annotations, timestamps, and location metadata are provided. Future work will expand the dataset with additional locations, viewpoints, and environmental conditions, and investigate data augmentation to better support underrepresented rip-current subtypes.

\newpage
\bibliographystyle{ACM-Reference-Format}
\bibliography{ref_kdd}

\appendix

\section{Additional Details of Dataset}
\subsection{Dataset Access}
The dataset is hosted on Hugging Face and can be downloaded from \texttt{https://huggingface.co/datasets/anonrip/RipScape}. It includes images for the training, validation, and test sets, along with their corresponding labels. The labels are provided in YOLO format and include three types: horizontal bounding boxes (BB), oriented bounding boxes (OBB), and polygon masks (Seg). Information such as location, time of capture, environmental conditions, and viewpoint is provided in \texttt{conditions.csv}.

\subsection{Dataset Statistics}
\begin{figure}[htbp]
  \centering
  \includegraphics[width=0.8\linewidth]{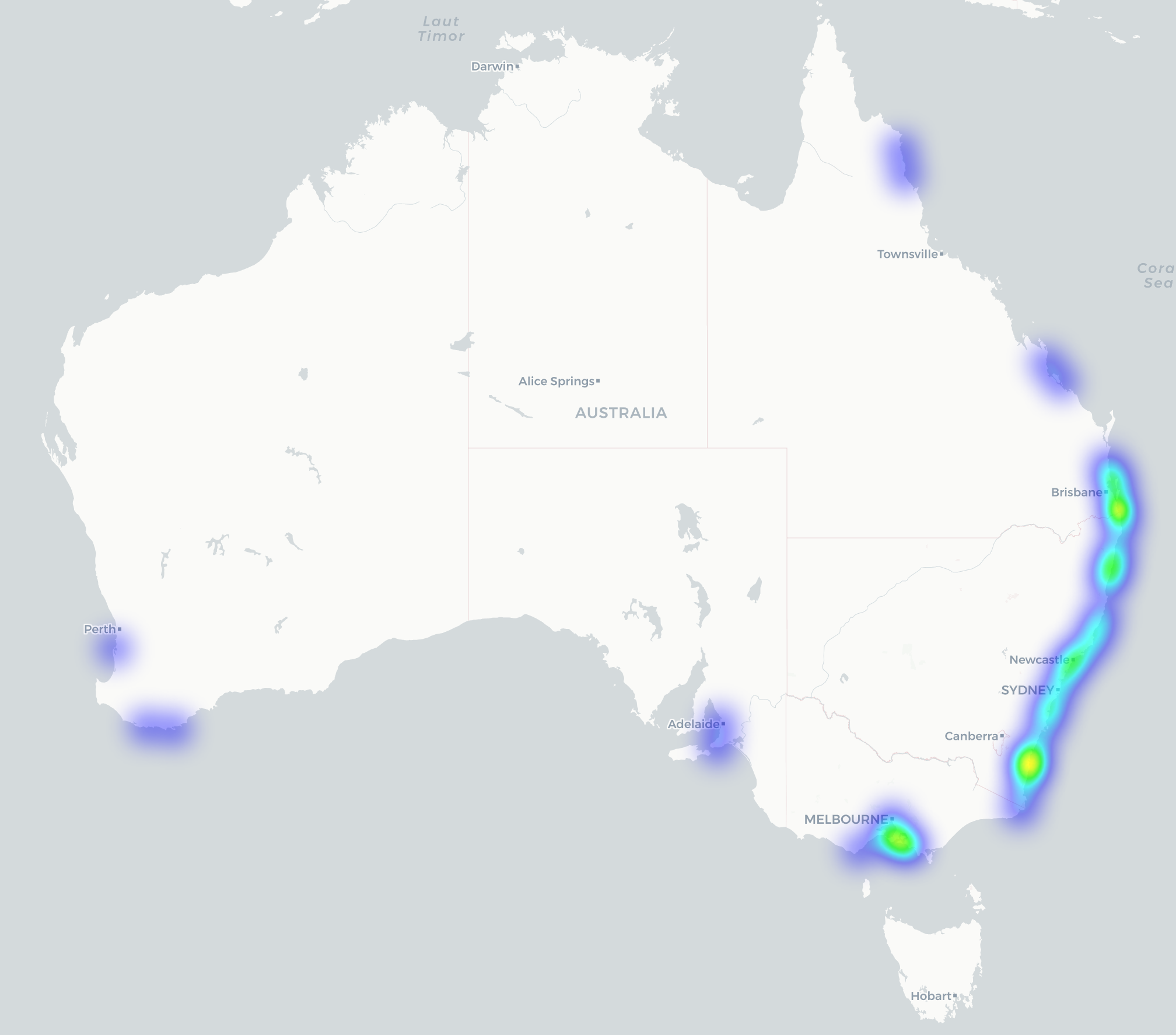}
  \caption{Geographic distribution of the dataset.}
  \Description{A map showing the geographic distribution of the data.}
  \label{fig:geo distri}
\end{figure}

\begin{figure}[htbp]
  \centering
  \includegraphics[width=1\linewidth]{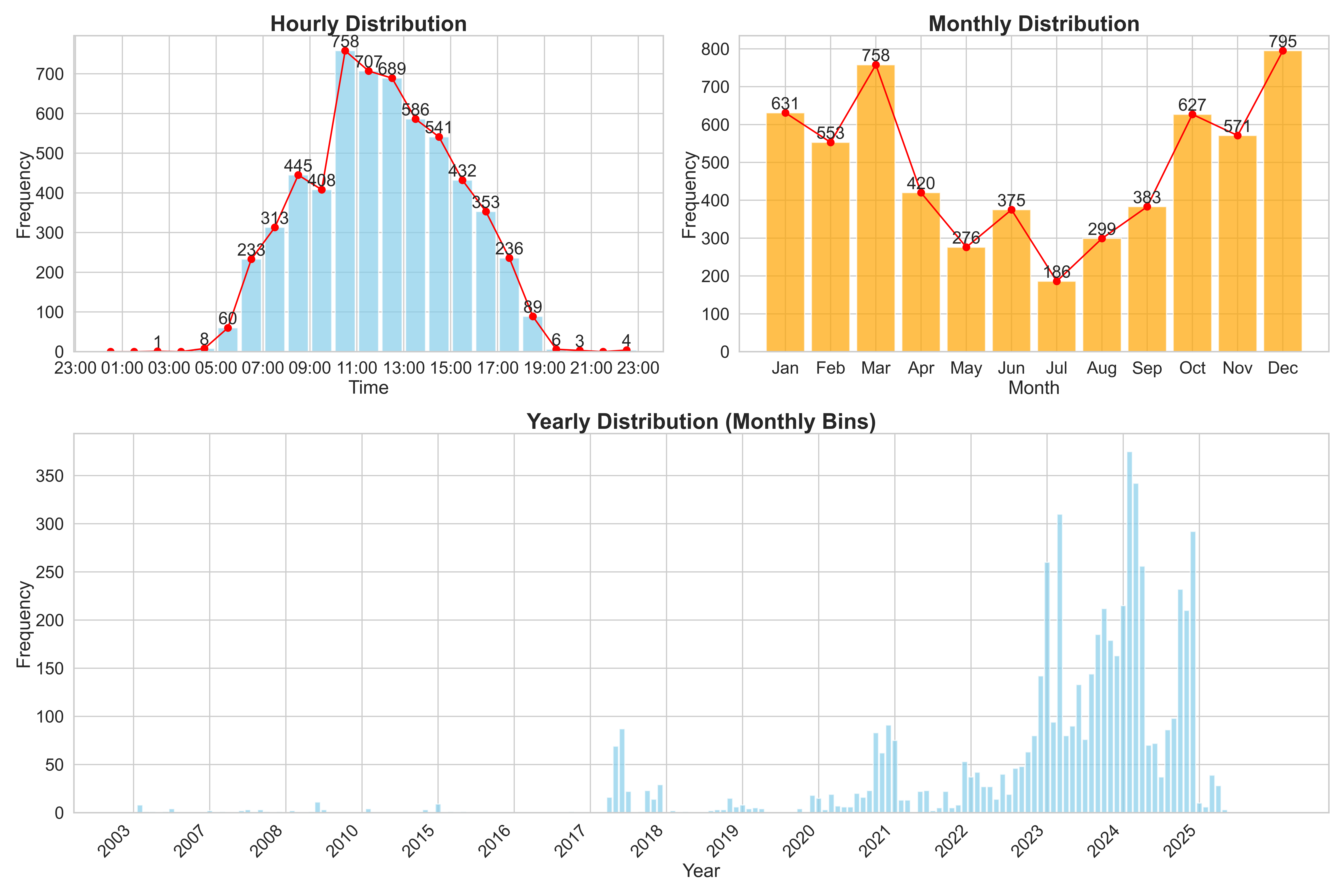}
  \caption{Time distribution of the dataset.}
  \Description{Charts showing the distributions of the dataset by collection time, month, and year.}
  \label{fig:time distri}
\end{figure}

\begin{figure}[htbp]
  \centering
  \includegraphics[width=1\linewidth]{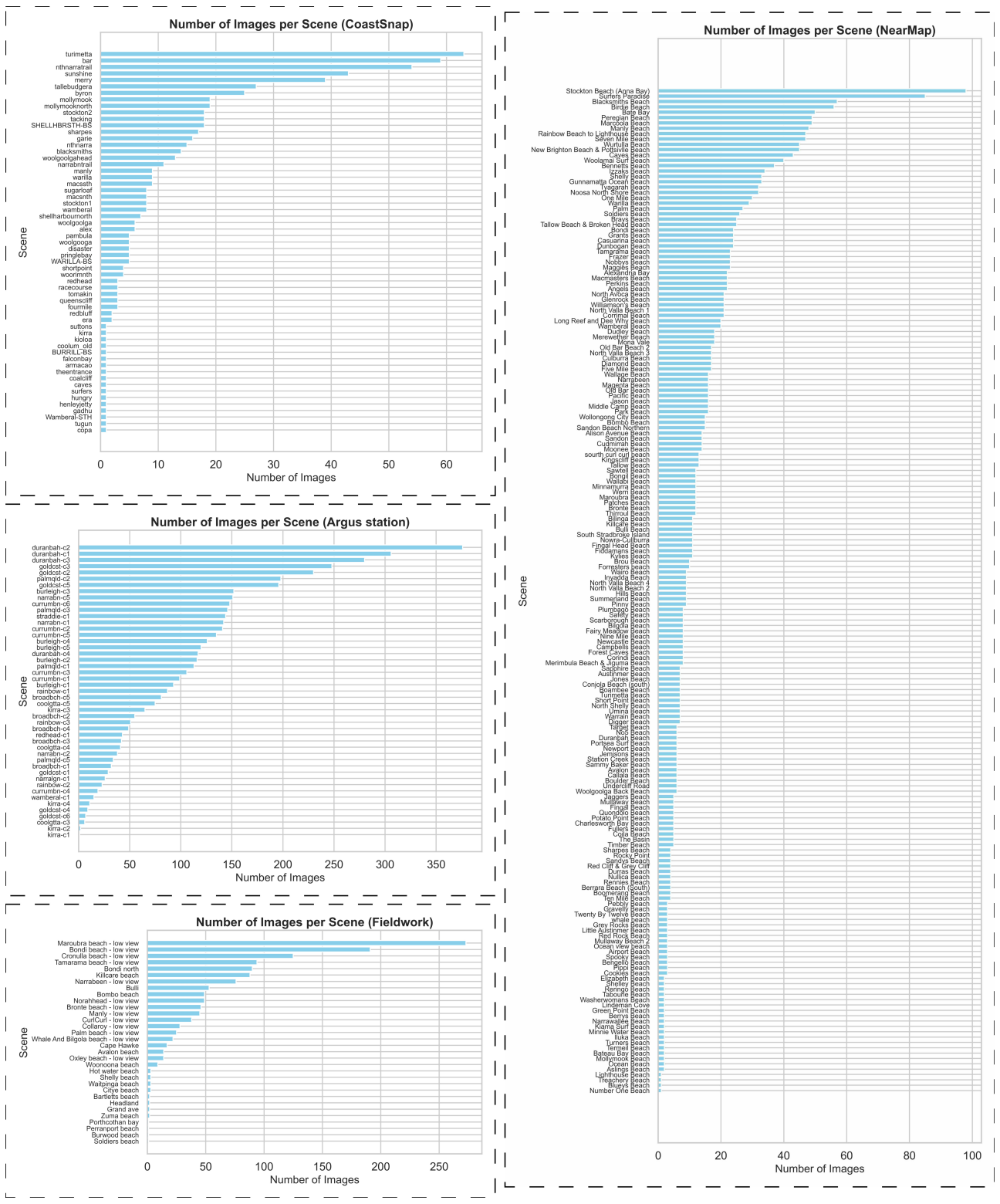}
  \caption{Scene distribution of the dataset.}
  \Description{Charts showing the distribution of scenes in the dataset.}
  \label{fig:scene distri}
\end{figure}

RipScape covers 301 coastal scenes across the Australian coastline, with data collected between 2003 and 2025. This long-term and geographically diverse collection captures substantial variations in beach environments, coastal conditions, and camera viewpoints. We define a scene as rip currents observed at a specific coastal location from a specific viewpoint. Images captured at the same beach are treated as distinct scenes when their camera locations or viewpoints differ substantially, while minor viewpoint changes that preserve the overall scene composition are considered part of the same scene. Figures~\ref{fig:geo distri},~\ref{fig:time distri} and~\ref{fig:scene distri} summarizes the geographic, temporal, and scene distributions of RipScape. Most images were collected along Australia's east coast, primarily between 2023 and 2025. The data cover daylight hours from 5 a.m. to 7 p.m., capturing variations in illumination throughout the day. More images were collected during summer and adjacent transitional months, consistent with seasonal variations in rip current occurrence. The number of images varies across scenes because rip current occurrence depends on local beach morphology, wave conditions, tide levels, and other environmental factors. Although this imbalance may introduce scene-level bias, it reflects the natural variability of rip current occurrence in real-world coastal environments. We therefore retain the original distribution rather than enforcing artificial balance. Table~\ref{tab:all_contained_info} summarizes the annotations and metadata provided in RipScape. Environmental metadata, including weather, wind speed, wave height, and wave period, are retrieved from the Open-Meteo API using the available geographic coordinates and acquisition times.

\begin{table}[htbp]
\centering
\caption{Overview of annotation and metadata of RipScape dataset.}
\label{tab:all_contained_info}
\resizebox{1\linewidth}{!}{
\begin{tabular}{l c c l}
\toprule
Item & Unit & Coverage & Source \\
\midrule
annotations (bb, obb, seg) & / & 100\% & Manually annotate \\
viewpoint label & / & 100\% & Manually annotate \\
location and time & / & 96.8\%, 87.7\% & Manually collect \\
weather and wind speed & / , km/h & 86.1\% & Open-Meteo \\
wave height and period & m, s & 86.1\% & Open-Meteo \\
\bottomrule
\end{tabular}}
\end{table}

\section{Additional Details of Models}
\subsection{Model Access}
The code can be accessed at: \url{https://github.com/qwerzxc24/Scene-invariant-rip-current-detector}.

\begin{figure*}[t]
  \centering
  \includegraphics[width=0.75\textwidth]{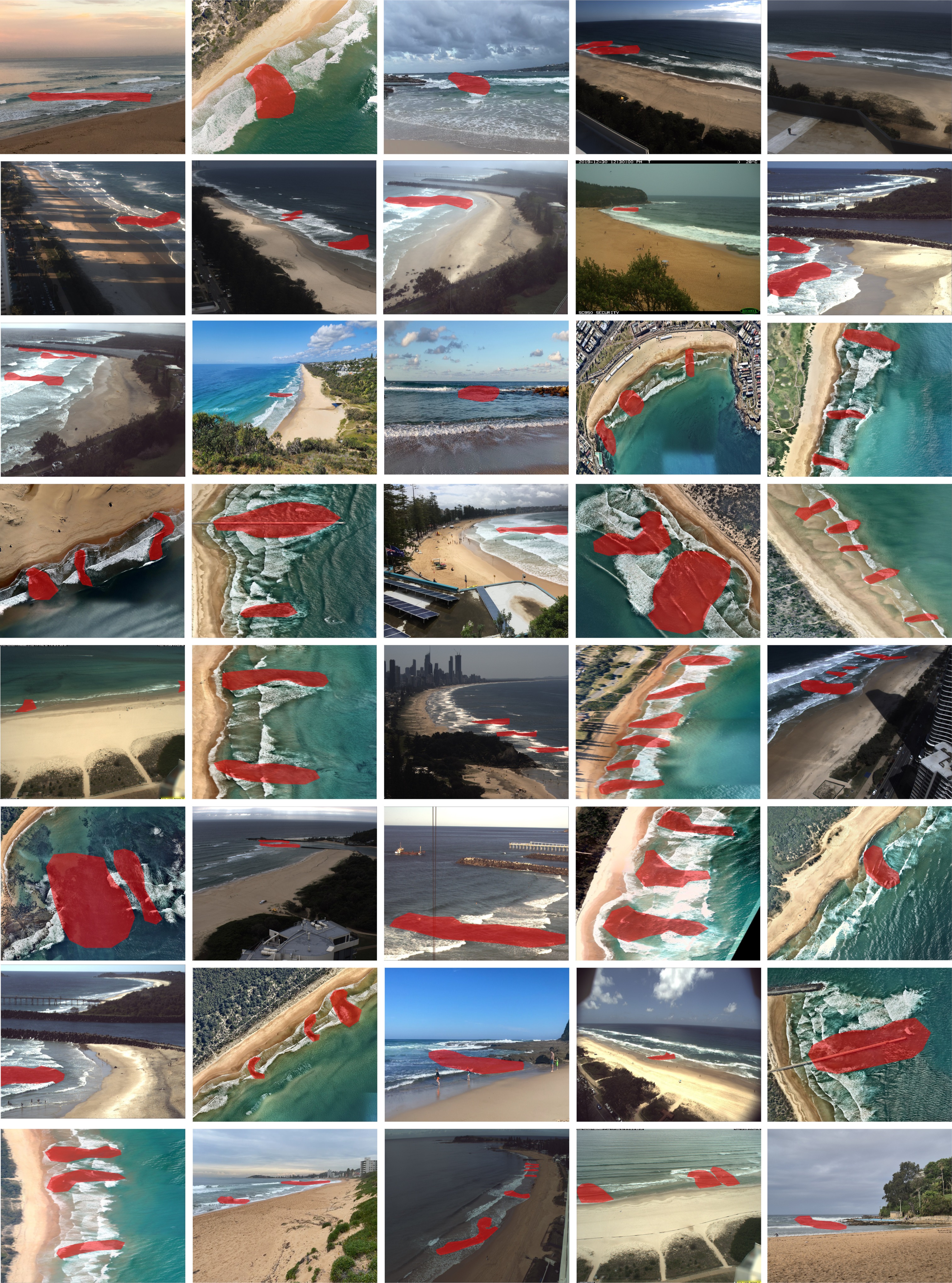}
  \caption{Example images from RipScape.}
  \Description{Sample images from the dataset.}
  \label{fig:annoSamples}
\end{figure*}

\subsection{Model Implementation Details}

Our model is optimized with a composite loss function consisting of five components: the reconstruction loss, the MMD loss, the supervised contrastive loss, the rip current segmentation loss, and the auxiliary head loss. The weighting coefficients $\lambda_{\mathrm{recon}}$, $\lambda_{\mathrm{MMD}}$, $\lambda_{\mathrm{supcon}}$, $\lambda_{\mathrm{seg}}$, and $\lambda_{\mathrm{aux}}$ are empirically set to $0.5$, $0.2$, $0.02$, $1$, and $0.9$, respectively. The proposed model is trained for up to 300 epochs using SGD with an initial learning rate of $0.01$, a momentum of $0.9$, mosaic augmentation, and an early-stopping patience of 30 epochs.

All benchmarked models were implemented using their official repositories without architectural modifications. Faster R-CNN, Mask Scoring R-CNN, and Mask2Former were implemented using MMDetection~\citep{mmdetection}; Oriented R-CNN, OrientedFormer, and Rotated RTMDet using MMRotate~\citep{zhou2022mmrotate}; and YOLOv8, YOLOv10, YOLOv11, and RT-DETR using Ultralytics~\citep{yolov8_ultralytics}. Mamba-YOLO was implemented using its official code~\citep{wang2025mambayolo}. All models were initialized from pretrained weights rather than random initialization. YOLOv8, YOLOv10, and YOLOv11 used official COCO-pretrained checkpoints. Mamba-YOLO and the proposed method used identical YOLOv8m pretrained weights for backbone initialization to ensure a fair comparison. The Faster R-CNN variants and OrientedFormer used ImageNet-1K pretrained ResNet-101 backbones, while Mask2Former and Rotated RTMDet-m-obb used ImageNet-1K pretrained Swin-S and CSPNeXt-M backbones, respectively. All benchmarked baselines followed their default training configurations, including learning rates, optimizers, and other hyperparameters, and were trained until convergence rather than for a fixed number of epochs. No modifications were made to the training data except for the required annotation format conversions.

\end{document}